\PassOptionsToPackage{hyperfootnotes=false}{hyperref}
\documentclass{article}
\usepackage{microtype}
\usepackage{graphicx}
\usepackage{booktabs}
\usepackage{multirow}
\usepackage[table]{xcolor}
\usepackage{placeins}
\definecolor{ours}{RGB}{226,238,252}
\definecolor{hl}{RGB}{245,245,245}

\usepackage{amsmath}
\usepackage{amssymb}
\usepackage{mathtools}
\usepackage{amsthm}
\usepackage{pifont}
\usepackage{enumitem}
\usepackage{tikz}
\usetikzlibrary{arrows.meta, positioning, calc, fit, backgrounds}

\usepackage{hyperref}

\usepackage[preprint]{icml2027}
\hypersetup{pdfsubject={}}

\icmltitlerunning{StePO: Step-Controlled Structural Evolution and Causal Attribution for Task-Level Prompt Optimization}

\begin{document}
\abovedisplayskip=4pt minus 1pt
\belowdisplayskip=\abovedisplayskip
\abovedisplayshortskip=0pt
\belowdisplayshortskip=3pt minus 1pt

\twocolumn[
  \icmltitle{\texorpdfstring{StePO: Step-Controlled Structural Evolution and Causal Attribution\\ for Task-Level Prompt Optimization}{StePO: Step-Controlled Structural Evolution and Causal Attribution for Task-Level Prompt Optimization}}

  \icmlsetsymbol{equal}{*}
  \icmlsetsymbol{lead}{\textdagger}
  \icmlsetsymbol{corr}{\textdaggerdbl}

  \begin{icmlauthorlist}
    \small
    \icmlauthor{Shanshan Li}{equal,tencent}
    \icmlauthor{Zixin Ding}{equal,tencent}
    \icmlauthor{Xinru Zhang}{equal,tencent}
    \icmlauthor{Ming Yi}{tencent}
    \icmlauthor{Zining Chen}{tencent}
    \icmlauthor{Xiaojian Li}{tencent}
    \icmlauthor{Shiyu Tian}{tencent}
    \icmlauthor{Peng Shi}{tencent}
    \icmlauthor{Zhiyuan Zhao}{lead,tencent}
    \icmlauthor{Qinglin Lu}{corr,tencent}
  \end{icmlauthorlist}

  \icmlaffiliation{tencent}{Tencent}

  \icmlcorrespondingauthor{Qinglin Lu}{qinglinlu@tencent.com}

  \icmlkeywords{prompt optimization, text-to-image generation, multi-objective optimization, LLM agents}

  \vskip 0.2in
]

\printAffiliationsAndNotice{\icmlEqualContribution \textsuperscript{\textdagger}Project leader. \textsuperscript{\textdaggerdbl}Corresponding author. }

\begin{abstract}
Automatic prompt optimizers decide each edit by asking a language model whether it will help. We study this loop in a regime it was not built for: a 55k-character system prompt that controls a text-to-image planner, where one evaluation renders hundreds of images, several metrics trade off against one another, and failures stem from how the prompt is organized rather than from any single sentence. We find that in this regime evaluation is slow, noisy and costly, and that over successive rounds accumulated edits bloat the prompt with redundant and contradictory rules. Motivated by this, we introduce \textbf{S}tep-Controlled \textbf{P}rompt \textbf{O}ptimization (\textbf{StePO}), a training-free optimizer in which every decision---how far to edit, which structural moves to allow, which spans to keep, and what to compress---is driven by measured outcomes. Although developed in this demanding setting, StePO is a general method for any task-level prompt optimization problem. On LeadGrid, our internal benchmark for nine-panel ads, StePO is state of the art among the baselines and outperforms a coding agent with full access to the training artifacts. On ViStoryBench~\citep{vistorybench}, it raises character-match count from 30.2 to 73.6, ahead of GEPA~\citep{gepa} under the same budget. On BBH~\citep{bbh},  it reaches 94.47\% macro accuracy across 27 tasks, ahead of all baselines. It also cuts the LeadGrid prompt by 37\% at no cost to the primary metrics.

\end{abstract}

\begin{figure*}[t]
\centering
\includegraphics[width=\textwidth]{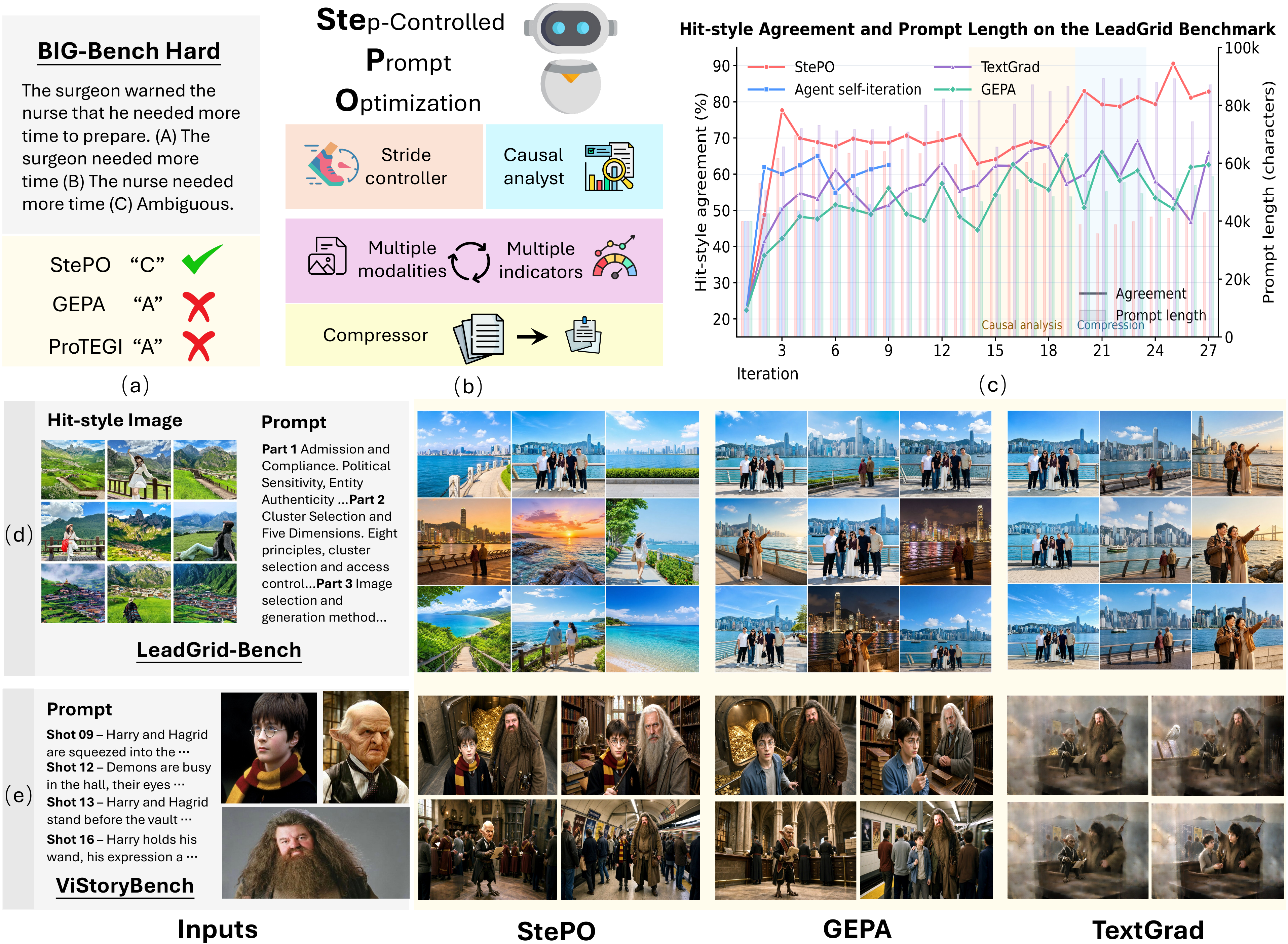}
\caption{\textbf{StePO at a glance.} (a)~A BBH example~\citep{bbh}. (b)~StePO's components. (c)~LeadGrid training curves (lines: hit-style agreement; bars: prompt length), with causal analysis at iterations 14--19 and compression at 20--23. (d,e)~Outputs for the same LeadGrid and ViStoryBench inputs.}
\label{fig:teaser}
\end{figure*}

\section{Introduction}
\label{sec:intro}
Modern text-to-image (T2I) products rarely expose the image generator to a user's request directly. Instead, a language-model planner first rewrites the request into a specification of what to draw, and the generator renders from this specification alone. When the product returns a storyboard or, as in the advertising system we study, a nine-grid advertisement (a 3×3 grid of images), the planner has also fixed the layout, the style of each panel, and the reference image that each panel must follow \citep{autot2is,vistorybench,xi2024make}. The advertising system is deployed in production on a messaging platform with billion monthly active users, and its planner serves every image advertisement on it. The planner is controlled entirely by its system prompt. In the advertising system we study, this prompt runs to roughly 55k characters and is maintained by hand. It reads less like an instruction than like a design document: it freezes an output schema, states rules that refer to one another across sections, enumerates exceptions, and closes with a self-check list.

Because the prompt is the only channel through which product requirements reach the generator, its quality determines what the product produces. We find that many failures in the final images, a violated layout, a panel following the wrong reference, a style that drifts across the set, actually originate in this document rather than in the planner or the generator (Figure~\ref{fig:teaser}). Yet hand-editing does not scale: at 55k characters, a rule is rarely stated in one place, a local change can silently override a rule declared three sections earlier, and nothing in the document records which of the two was meant to win.

A natural approach is automatic prompt optimization (APO) \citep{protegi,prismduel}. APO methods are built for a setting different from ours, and the difference can be stated as four assumptions that they make and we cannot. (i) Feedback is cheap and near-deterministic: one pass over our training set renders 450 images and calls several VLM judges, taking tens of minutes, and two passes over the same prompt can differ by several points. Even with the prompt and the judges held fixed, image--text scores fluctuate from run to run, and extensive search requires a large amount of evaluation resources. (ii) The optimizer can forecast its own edits: as Table~\ref{tab:motivation} shows, over eight consecutive reverted rounds, the optimizer predicted a gain of $+5.5$ to $+7.0$ points every time; the realized mean change was $-5.5$. Without step control, existing methods still rewrite up to $94\%$ of the prompt in late rounds and suffer single-metric drops of up to $15.7$ points (see Appendix~\ref{app:step_evidence} and Table~\ref{tab:step_evidence} for details).
(iii) One scalar objective suffices: We must deploy one prompt whose request fidelity, style agreement, and render success trade off late in optimization; for example, the planner can raise subject consistency by omitting subjects, at the cost of diversity. A fixed scalarization hides these trade-offs and biases the search. (iv) Edits are local and additive. Many failures are organizational, such as a global rule overriding a local exception, and no local insertion repairs them. Instead, late-round prompts from APO methods and self-iterating coding agents accumulate redundant and even contradictory rules (Figure~\ref{fig:teaser}c).

\begin{table}[!t]
\caption{Optimizer self-forecasts and late-stage (rounds 11+) edit dynamics of existing methods on LeadGrid ($39{,}977$-char factory prompt). $E_t$ is line-diff characters (\% of parent in parentheses). ``Mean'' and ``Worst'' drop are the average and largest single-metric drops in rejected late rounds relative to the best prompt so far.}
\label{tab:motivation}
\centering
\small
\setlength{\tabcolsep}{1.5pt}
\renewcommand{\arraystretch}{1.15}
\begin{tabular*}{\columnwidth}{@{\extracolsep{\fill}}lccccc@{}}
\toprule
Method & \shortstack{Early\\$E_t$} & \shortstack{Late\\$E_t$} & \shortstack{Max late\\$E_t$} & \shortstack{Mean\\drop} & \shortstack{Worst\\drop} \\
\midrule
Self-forecast & \multicolumn{3}{c}{Predicts $+5.5$ to $+7.0$pp (8 reverts)} & $-5.5$ & $-10.0$ \\
\midrule
TextGrad & $29$k ($49\%$) & $32$k ($39\%$) & $75$k ($94\%$) & $-7.4$ & $-13.2$ \\
GEPA & $5.7$k ($13\%$) & $4.9$k ($10\%$) & $9.4$k ($19\%$) & $-8.9$ & $-15.7$ \\
Coding agent & $18$k ($43\%$) & $5.3$k ($12\%$) & $6.9$k ($16\%$) & $-5.5$ & $-10.2$ \\
\bottomrule
\end{tabular*}
\vspace{-6pt}
\end{table}

We therefore ask: \emph{how should one optimize a long, structured prompt when every evaluation is slow, noisy, and multi-objective?}

We propose \textbf{StePO}, a training-free method that sizes ev-
ery edit from measured outcomes and attributes gains to the edits that produced them rather than rewriting freely. Each round clusters the current failures into a few root problems and repairs several of them in one edit, so fewer evaluations are needed. An LLM judge then compares the candidates on all metrics jointly instead of on a scalarized score. Four mechanisms address the remaining assumptions:
\begin{itemize}[leftmargin=1.2em,itemsep=1pt,topsep=2pt,parsep=0pt]
\item \textbf{Adaptive step control (ASC)} sets each round's edit budget from the \emph{measured} outcome of the previous round (its normalized edit distance, its net gain, and its collateral damage on untargeted metrics) rather than from the optimizer's forecast.
\item \textbf{Structural prompt reparameterization (SPR)} adds structural moves to the action space (reordering execution steps, inserting intermediate specifications, and narrowing the scope of global rules), making organizational repairs reachable in one round.
\item \textbf{Multi-ridge span attribution (MR-SAR)} runs a small orthogonal ablation over the spans that separate Pareto champions when progress stalls, isolating the spans that must stay and those that only help together.
\item \textbf{Causal-locked compression} finally rewrites the prompt into a single top-to-bottom flow with one self-check item per rule, keeping every locked span and auditing the output schema.
\end{itemize}

Nothing in \textbf{StePO} is specific to \textit{images}: it applies whenever one prompt is shared across many requests. On \textbf{LeadGrid}, built from our production system, \textsc{StePO} raises hit-style agreement from $45.5\%$ to $72.4\%$, exceeding TextGrad by $6.2$ points, GEPA by $8.0$, and a self-iterating coding agent by $11.0$, while shortening the prompt by $37\%$. On ViStoryBench, it raises prompt alignment from $1.48$ to $2.79$ and the character-match count from $30.2$ to $73.6$, ahead of ProTeGi and GEPA under the same budget. On BBH, a text-only suite, it reaches $94.47\%$ macro accuracy over 27 tasks, ahead of all baselines.

\textbf{Contributions}. (1) We characterize a practically important setting, optimizing a long, structured system prompt under slow, noisy, multi-objective feedback, and show where the assumptions of existing APO break. (2) We propose \textbf{StePO}, a general, training-free method for task-level prompt optimization built on measured step control, structural reparameterization, factorial span attribution, and attribution-locked compression. (3) On LeadGrid, ViStoryBench, and BBH, \textbf{StePO} beats strong APO baselines and a self-iterating coding agent, and cuts the production prompt by $37\%$.

\section{Related Work}
\label{sec:related}

Prior work on prompt optimization for image generation improves one request at a time. \citet{opt2i,lmbbo} rewrite a user prompt until an image--text consistency score rises; \citet{maestro,genpilot,prismduel} add multi-agent critique, VLM judges or bandit selection; Promptist \citep{promptist} trains the rewriter with reinforcement learning, and MemoGen \citep{memogen} carries a memory of earlier fixes into later rounds. Multi-image pipelines such as Auto-T2IS and VISTA \citep{autot2is,vista} and the systems compared in ViStoryBench \citep{vistorybench} rely on a long planner instruction, but it is hand-written and stays fixed. We optimize that instruction offline, for all requests at once, with every candidate judged on hundreds of rendered images.

A second line tunes one prompt for a whole task: ProTeGi, TextGrad, Trace and FeedBack Descent \citep{protegi,textgrad,ding2026scaling,trace,feedbackdescent} turn critiques into textual gradients; APE, OPRO, EvoPrompt and PromptBreeder \citep{ape,prismduel,opro,evoprompt,promptbreeder} search or evolve candidate strings; DSPy and MIPROv2 \citep{dspy,miprov2} add demonstrations, and MetaSPO \citep{metaspo} meta-learns system prompts. GEPA and ParetoPrompt \citep{gepa,paretoprompt} come closest to us in keeping a Pareto set over several metrics, and coding agents now serve as the optimizer itself, mining past trajectories and rewriting prompts or skill files in place \citep{casd,ruleevolve,xue2026past,zhang2026revisiting}. These methods take a single evaluation at face value, although repeated runs of one image pipeline can differ by several points \citep{gecko2k}, and leave edit size uncontrolled, bloating the prompt (Figure~\ref{fig:teaser}(c)). Pareto selection picks \textit{candidates}, not the \textit{edit} that helped.

A third line edits long contexts and \textit{attributes} performance to parts of a prompt: ACE \citep{ace} rewrites a long context through small deltas, GRACE \citep{grace} gates updates and compresses when progress stalls, SAMMO \citep{sammo} searches over prompts parsed as symbolic programs, and aPSF and ProCut \citep{apsf,procut} attribute performance to prompt factors or segments one at a time. With a full evaluation taking tens of minutes, one-at-a-time probing is costly and cannot see edits that help only in combination, and these methods struggle to shorten a prompt across sections without lowering several metrics. We attribute credit only among the edits separating two accepted champions, measure their interaction with an orthogonal ablation design, lock the spans that attribution marks necessary, and compress the rest. Extended discussion is in Appendix~\ref{app:related}.

\begin{figure*}[t]
\centering
\includegraphics[width=\textwidth]{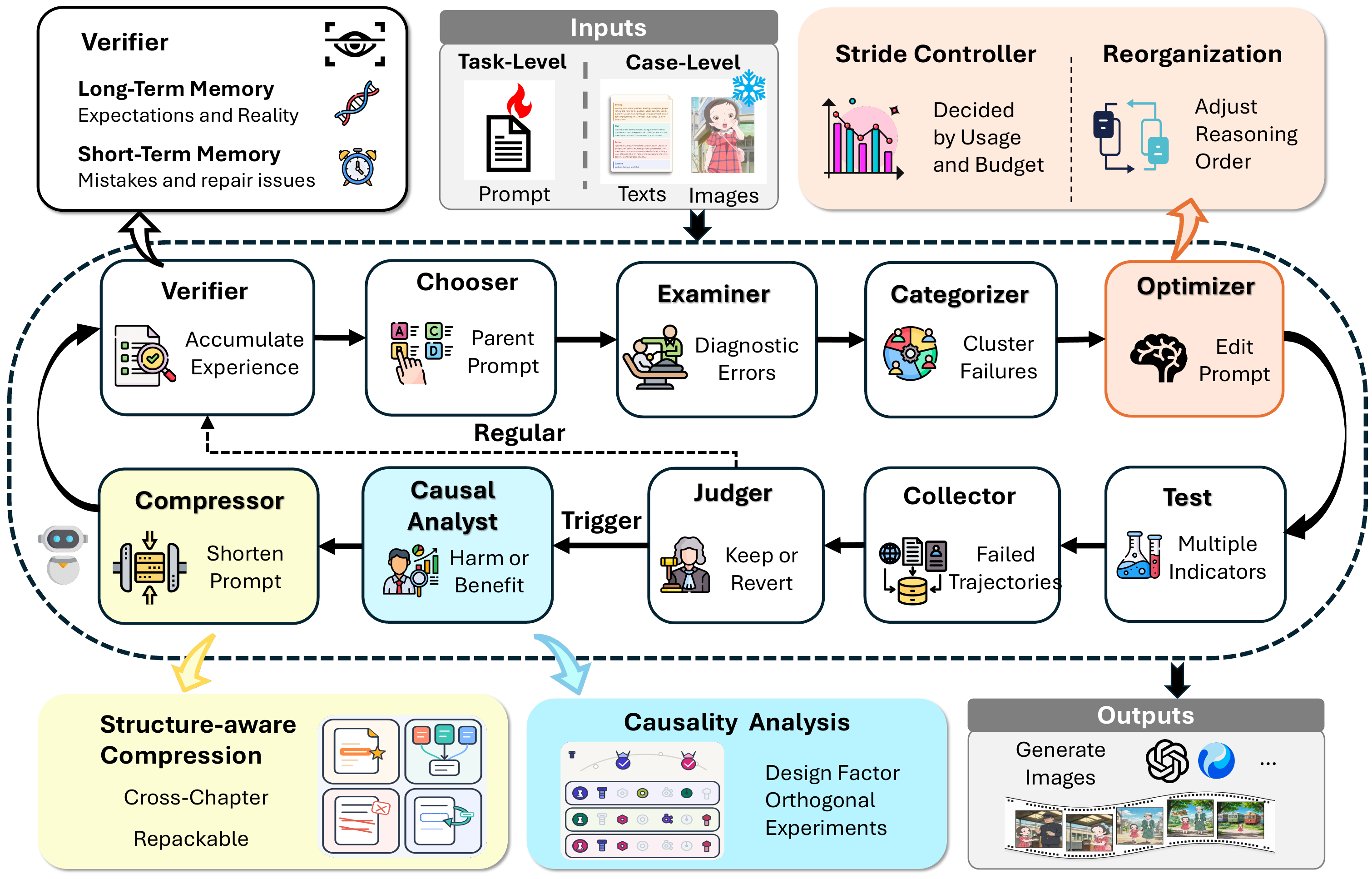}
\caption{Overview of StePO. The inputs are the task-level prompt being optimized and the frozen case-level texts and images. A regular round (dashed loop) runs Chooser $\to$ Examiner $\to$ Categorizer $\to$ Optimizer $\to$ Test $\to$ Collector $\to$ Judger $\to$ Verifier. The Optimizer is governed by ASC (Sec.~\ref{sec:asc}), a deterministic step controller, and may reorganize the prompt (SPR, Sec.~\ref{sec:spr}). When the optimization stalls, the Judger triggers the Causal Analyst (MR-SAR, Sec.~\ref{sec:mrsar}) and then the Compressor (Sec.~\ref{sec:compression}). The Verifier keeps a long-term memory of expected versus measured effects and a short-term memory of recent mistakes.}
\label{fig:overview}
\end{figure*}

\section{Problem Setup and Overview}
\label{sec:problem}

\textbf{Formulation.} We optimize one system prompt $P$ for all requests. An LLM planner specifies each panel's caption, layout, style, and reference images. A frozen generator renders the panels. The parser requires a fixed set $\mathcal{I}_{\text{inv}}$ of placeholders, output keys, and format markers.

Let $\mathbf{f}(P)$ be the vector of expected scores on $M$ primary metrics, such as product fidelity and style agreement. The render rate $g(P)$ is the fraction of requests that render successfully. We require a minimum rate $g_{\min}$ and solve
\begin{equation}
\label{eq:objective}
\max_P\,\mathbf{f}(P)
\quad\text{s.t.}\quad g(P)\ge g_{\min},\ \mathcal{I}_{\text{inv}}\subseteq P.
\end{equation}
We assess each metric separately. An edit that breaks the output format is ineligible regardless of its scores.

\textbf{Recurring failures.} We evaluate each candidate on the full training set $R$ times. A failure enters the table if it recurs in at least two thirds of the runs. In round $t$, we compare the parent and candidate votes on each metric $m$ (Appendix~\ref{app:consensus}). Requests that switch from fail to pass form $\mathrm{Fixed}_{t,m}$; those that switch from pass to fail form $\mathrm{Broken}_{t,m}$. The collateral damage ratio (CDR) counts newly broken requests per fix:
\begin{equation}
\label{eq:cdr}
\mathrm{CDR}_{t,m}=\frac{|\mathrm{Broken}_{t,m}|}{\max(1,|\mathrm{Fixed}_{t,m}|)}.
\end{equation}
Fixing five requests and breaking four yields one extra pass (CDR $=4/5$). Fixing one without breaking any yields the same improvement with zero collateral damage.

\textbf{The optimization loop.} The \emph{Chooser} selects the factory prompt or a previously accepted version as the parent. The \emph{Examiner} diagnoses each failure from the rendered images, reference images, and planner output. The \emph{Categorizer} groups these diagnoses by cause. To limit overfitting, the \emph{Optimizer} edits the parent using the failure table, grouped diagnoses, and past lessons rather than raw examples. \mbox{After \emph{Test}} runs $R$ full evaluations, the \emph{Collector} updates the failure table and flags cases the edit fixed or broke. The \emph{Judger} decides whether to keep or revert the edit based on mean scores, CDRs, and the prompt diff. The \emph{Verifier} records how the results compare with expectations. When search stalls, the \emph{Judger} triggers \mbox{MR-SAR} (Sec.~\ref{sec:mrsar}) \mbox{followed by compression} (Sec.~\ref{sec:compression}).

\section{Method}
\label{sec:method}

\subsection{Adaptive Step Control (ASC)}
\label{sec:asc}

ASC sets the next budget from the current edit's size, measured gain, and collateral damage. In round $t$, $B_t$ is the target fraction to change; the realized step $d_t$ is the edited character count over the parent length. ASC computes the net gain $G_t$ only after the \emph{Judger} accepts or rejects the edit. It uses this score to set the next budget, never to decide which edits to keep:
\begin{equation}
\label{eq:netgain}
G_t=\overline{\Delta f}_t-\lambda_{\mathrm{cdr}}\min\bigl(\overline{\mathrm{CDR}}_t,c\bigr)-\lambda_g D^g_t.
\end{equation}
Here $\overline{\Delta f}_t$ is the mean parent-to-candidate change over the $M$ metrics, each averaged over $R$ runs; $\overline{\mathrm{CDR}}_t$ is the mean CDR across metrics, capped at $c$; and $D^g_t$ is the render-rate drop in percentage points, zero if the rate does not fall. An edit succeeds ($S_t$) if it is accepted with $G_t\ge\delta$. It harms ($H_t$) if $G_t\le-\delta$, collateral damage or render loss crosses its threshold, or a rejected edit sharply cuts a primary score.

Let $r_t=d_t/B_t$ be the fraction of the budget used and $u$ the threshold for a large edit. With budget limits $B_{\min}$ and $B_{\max}$, ASC sets the next budget $B_{t+1}$ as follows:
\begin{equation}
\label{eq:asc}
\thinmuskip=2mu \thickmuskip=3mu
B_{t+1}=
\begin{cases}
\min(\gamma_{+}B_t,B_{\max}) & S_t,\,r_t\ge u,\\
\max(B_{\min},\min(\beta B_t,\alpha d_t)) & S_t,\,r_t<u,\\
\max(\gamma_{-}B_t,B_{\min}) & \neg S_t,\,H_t,\\
h(B_t,d_t) & \text{otherwise}.
\end{cases}
\end{equation}
After a large successful edit, ASC expands the budget by a factor $\gamma_+$. For a small success, it targets $\alpha$ times the actual step size, capped at a fraction $\beta$ of the budget. If $S_t$ fails but $H_t$ holds, ASC shrinks the budget by a factor $\gamma_-$. If neither condition holds, the fallback rule $h$ uses a separate threshold $v$. It shrinks the budget for $r_t\ge v$ and expands it for $r_t<v$. After $K_{\text{esc}}$ consecutive reverts, if that updated budget satisfies $B_{t+1}\le B_{\text{esc}}$, ASC resets it to a probe $B_{\text{probe}}$. The hyperparameter values are in Appendix~\ref{app:impl}.

\subsection{Structural Prompt Reparameterization (SPR)}
\label{sec:spr}

SPR gives the \emph{Optimizer} three ways to reorganize a prompt when the right rules are already present but poorly arranged. 

\emph{(i) Reordering steps.} The \emph{Optimizer} changes the order in which the planner applies existing rules. If the choice of style depends on the panel layout, the revised prompt asks the planner to settle the layout before choosing a style. \emph{(ii) Intermediate specifications and shared templates.} The \emph{Optimizer} adds a short specification of decisions that later steps need. It moves repeated instructions into a shared template, so a single edit reaches every section that uses it. \emph{(iii) Narrowing rule scope.} When a global rule overrides a local exception, the \emph{Optimizer} restricts the rule to the panels or conditions for which it was intended. 

The \emph{Optimizer} can combine all three moves with local edits in any round. The same budget $B_t$ and evaluation procedure apply to the entire edit.

\begin{figure*}[t]
\centering
\includegraphics[width=\textwidth]{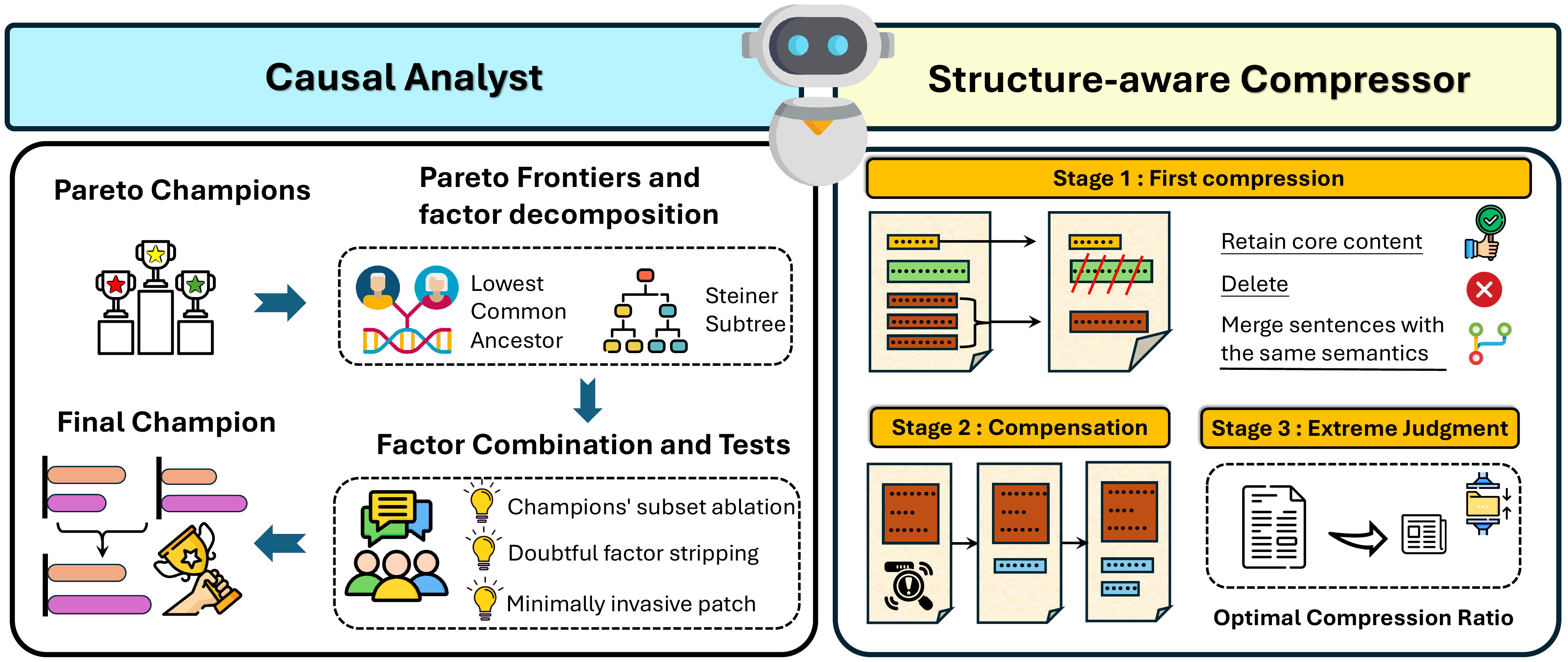}
\caption{Stall handling. \textbf{Left:} from the $\varepsilon$-Pareto front of accepted prompts, the Causal Analyst takes their lowest common ancestor (LCA) and the Steiner subtree of edges that connect it to each champion, cuts those edges into diff hunks, and tests a few factor combinations. \textbf{Right:} compression in three stages: a first cut, repair of dropped general rules when that cut falls short, then a stop decision that keeps the best evaluated draft.}
\label{fig:method}
\end{figure*}

\subsection{Multi-Ridge Span Attribution (MR-SAR)}
\label{sec:mrsar}

One prompt may preserve product details better; another may match the reference style more closely. For a tolerance $\varepsilon$, one prompt dominates another if it trails by at most $\varepsilon$ on each primary metric and leads by more than $\varepsilon$ on at least one. We call the undominated prompts on this front \emph{ridges}. MR-SAR starts when at least two accepted prompts lie on the $\varepsilon$-Pareto front, the budget is at or below the stall threshold $B_{\text{stall}}$, and the last $K_{\text{rev}}$ rounds all ended in reverts across at least two distinct parents.

\textbf{From edits to factors.} The \emph{Causal Analyst} traces the champions to their lowest common ancestor $P_{\mathrm{anc}}$ (Figure~\ref{fig:method}, left). The edges joining $P_{\mathrm{anc}}$ to the champions form their Steiner subtree, and each edge is cut into diff hunks labeled by section and by the inserted or deleted text. Each hunk is paired with its metric changes and the requests whose pass rates shifted by at least $1/3$. Spans implementing the same mechanism form one factor.

\textbf{Testing interactions.} The analyst tests up to $V_{\max}$ variants of three kinds: \emph{subset ablations} that apply only some of the champions' factors, \emph{doubtful-factor stripping} that removes one factor whose effect is unclear, and \emph{minimally invasive patches} that add a small fix to a tested combination. For two factors, the indicators $a,b\in\{0,1\}$ specify which are applied to $P_{\mathrm{anc}}$. Let $y_m(a,b)$ be the $R$-run mean of metric $m$. The interaction $I_m$ measures how much the joint gain exceeds the sum of the individual gains:
\begin{equation}
\label{eq:interaction}
I_m=y_m(1,1)-y_m(1,0)-y_m(0,1)+y_m(0,0).
\end{equation}
We treat the pair as synergistic if $I_m$ exceeds the noise floor $\eta$ and removing either factor substantially lowers the score.

\textbf{Span selection.} We choose a Pareto-optimal $P_{\text{par}}$ that meets the render guardrail and loses at most $\eta$ per primary metric. The locked set $\mathcal{H}_{\text{lock}}$ includes synergistic bundles, spans that help alone, and rules whose removal caused large losses or rendering failures in the tested variants; factors with net negative collateral are dropped. Because MR-SAR only recombines edits that already passed evaluation, its cost stays within $V_{\max}$ evaluations for any number of hunks.

\subsection{Causal-Locked Structure-Aware Compression}
\label{sec:compression}

\noindent\textbf{Stage 1: initial cut.} The \emph{Compressor} rewrites $P_{\text{par}}$ in execution order, preserving $\mathcal{H}_{\text{lock}}$ (Figure~\ref{fig:method}, right). It retains core content, deletes redundant clauses, merges sentences with the same meaning into one home section, turns accumulated patches into a single top-to-bottom flow, and pairs each remaining rule with one self-check. To remove at least a fraction $\rho_0$ of the original characters, we set the length limit to $C_{\max}=\lfloor(1-\rho_0)|P_{\text{par}}|\rfloor$. Before rendering, an offline audit checks $\mathcal{I}_{\text{inv}}$, output keys, and anchors of locked spans. It rejects drafts that copy case identifiers or brand names from training requests.

\textbf{Stage 2: compensation.} We evaluate each draft over $R$ runs. If performance drops, the \emph{Compressor} inspects the affected requests for general rules lost or weakened during compression. It restores those rules in the best draft so far without exceeding $C_{\max}$ or adding case-specific exceptions.

\textbf{Stage 3: stop decision.} An LLM judge reads the uncompressed parent, every compressed draft, and the requests that got worse. It accepts a draft if it meets the render guardrail and matches or improves on $P_{\text{par}}$ across all primary metrics. A drop within the noise tolerance $\eta_c$ is acceptable only if another metric or a core submetric improves. Repairs also stop when scores plateau, further gains come at the expense of another metric, or the iteration limit is reached. Its feedback records the shortest length ratio that kept every primary metric, i.e., the optimal compression ratio.

We retain the best draft and reset the edit budget to $[B^{\text{post}}_{\min},B^{\text{post}}_{\max}]$. Only this draft and its descendants can serve as parents in subsequent rounds.

\section{Experiments}
\label{sec:exp}

\subsection{Setup}
\label{sec:setup}

\textbf{Benchmarks.} \emph{LeadGrid}, our internal benchmark for nine-panel ads, has 50 training and 131 test requests. From product and style descriptions alone, the planner picks a style, assigns products to panels, and writes one prompt per panel (450 images per training pass). We use \emph{ViStoryBench Lite}~\citep{vistorybench} for story visualization (8 training and 12 test stories). On \emph{BBH}~\citep{bbh}, we optimize one instruction per task. All 27 tasks share the same split seed and initial instruction: ``Let's solve the problem.''

\textbf{Metrics.} On LeadGrid, the VLM checks panels against product references in a strict forward pass and a reverse pass to reduce position bias; \emph{reference fidelity} requires all nine panels to pass both checks. \emph{Hit-style agreement} requires matching the selected style in layout, color tone, narrative, text--image structure, and human presence. \emph{Render rate} is the fraction of requests with a parseable plan and all nine panels rendered and assembled. On ViStoryBench Lite, \texttt{gemini-3.5-flash} scores prompt alignment (PA) as the mean of scene, shot, character interaction (CI), and individual action (IA) under the original rubric~\citep[Appendix~H]{vistorybench}. We measure style (CSD) and identity (CIDS) similarity to references (Cross) and across generated shots (Self). Other official metrics are character-count matching (CM), Inception score (Inc), aesthetics (Aes), and character copying from references (CFL). On BBH, we report the unweighted mean of task accuracies.

\begingroup
\clubpenalty=10000
\textbf{Baselines and protocol.} On LeadGrid, we compare StePO with GEPA~\citep{gepa}, TextGrad~\citep{textgrad}, and Cursor's coding agent running \texttt{gemini-4-argon-high}. The agent revises the prompt under the same overfitting checks and decides for itself which edits to keep and when to stop. On ViStoryBench Lite, we compare StePO with ProTeGi~\citep{protegi} and GEPA. The BBH baselines are OPRO, TextGrad, aPSF, GEPA, and ProTeGi.\par
\endgroup

\begin{table*}[t]
\caption{ViStoryBench Lite test results, averaged over three runs with Hunyuan-Image 3.5 Preview. All methods render every shot. Lower CFL is better. Best in \textbf{bold}, second best \underline{underlined}.}
\label{tab:vistory}
\centering
\small
\setlength{\tabcolsep}{5.7pt}
\renewcommand{\arraystretch}{1.15}
\begin{tabular}{l cc cc ccccc cccc}
\toprule
& \multicolumn{2}{c}{CSD} & \multicolumn{2}{c}{CIDS} & \multicolumn{5}{c}{Prompt alignment (PA)} & \multirow{2}{*}{CM} & \multirow{2}{*}{Inc} & \multirow{2}{*}{Aes} & \multirow{2}{*}{CFL} \\
\cmidrule(lr){2-3}\cmidrule(lr){4-5}\cmidrule(lr){6-10}
Method & Cross  & Self & Cross  & Self  & Scene  & Shot & CI  & IA  & \cellcolor{hl}Avg & & & & \\
\midrule
Factory prompt & 0.358 & \textbf{0.781} & 0.460 & \underline{0.709} & 1.775 & 2.462 & 0.831 & 0.833 & \cellcolor{hl}1.475 & 30.15 & 6.122 & 5.153 & \underline{0.523} \\
ProTeGi & 0.409 & 0.673 & \underline{0.493} & 0.641 & \underline{2.496} & 2.683 & 1.598 & 1.333 & \cellcolor{hl}2.028 & 54.43 & \textbf{10.32} & 5.252 & \textbf{0.517} \\
GEPA & \underline{0.419} & \underline{0.770} & 0.474 & 0.649 & 2.458 & \textbf{2.976} & \underline{2.087} & \underline{1.944} & \cellcolor{hl}\underline{2.366} & \underline{57.96} & 8.437 & \underline{5.259} & 0.529 \\
\rowcolor{ours}
\textbf{StePO (ours)} & \textbf{0.425} & 0.698 & \textbf{0.588} & \textbf{0.726} & \textbf{3.129} & \underline{2.808} & \textbf{2.843} & \textbf{2.389} & \textbf{2.792} & \textbf{73.56} & \underline{8.866} & \textbf{5.394} & 0.542 \\
\bottomrule
\end{tabular}
\end{table*}

Within each task, all methods share the same search budget, initial prompt, and models. On LeadGrid, the coding agent runs in Cursor, and all optimizers use \texttt{gemini-4-argon-high}. \texttt{GPT-5.6-luna} plans and evaluates the grid, while \texttt{GPT-image-2} renders each panel. On ViStoryBench Lite and BBH, \texttt{grok-4.6-high} optimizes the prompt. On ViStoryBench Lite, \texttt{Hunyuan-3} plans each shot and \texttt{Hunyuan-Image-3.5-Preview} renders it. On BBH, \texttt{Hunyuan-4-Flash} serves as planner and judge at temperature~0. We freeze each method's best training prompt and average test scores over six runs on LeadGrid and three each on ViStoryBench Lite and BBH.

\subsection{Results on LeadGrid}
\label{sec:unseen}

\begin{table}[t]
\caption{LeadGrid test scores (\%), averaged over six runs on 131 requests. All ablations use the same search budget. The regular loop omits MR-SAR and compression.}
\label{tab:leadgrid}
\centering
\small
\setlength{\tabcolsep}{4pt}
\renewcommand{\arraystretch}{1.15}
\begin{tabular}{lccc}
\toprule
Method & \shortstack{Reference\\fidelity} & \shortstack{Hit-style\\agreement} & \shortstack{Render\\rate} \\
\midrule
Factory prompt & 81.1 & 45.5 & 80.2 \\
Coding agent & 86.1 & 61.4 & 77.5 \\
GEPA & 84.5 & 64.4  & 78.8\\
TextGrad & 84.2 & 66.2 & 73.5 \\
\midrule
Without ASC & 85.6 & 48.8 & 79.5 \\
Without SPR & 79.9 & 47.7 & \textbf{81.6} \\
Without compression & 84.5 & 70.8 & 78.8 \\
Regular loop only & \textbf{89.0} & 59.2 & 75.1 \\
\midrule
\rowcolor{ours}
\textbf{StePO} & 86.8 & \textbf{72.4} & 78.1 \\
\bottomrule
\end{tabular}
\end{table}

\textbf{Comparison with baselines.} In Table~\ref{tab:leadgrid}, StePO raises hit-style agreement from $45.5\%$ to $72.4\%$, exceeding TextGrad by $6.2$ percentage points and GEPA by $8.0$. StePO also leads both methods in reference fidelity at $86.8\%$. Its render rate of $78.1\%$ falls just below GEPA's $78.8\%$ and above TextGrad's $73.5\%$. The coding agent comes closest on fidelity at $86.1\%$, yet trails StePO by $11.0$ points on style. In Figure~\ref{fig:teaser}(c), the agent reaches its peak training agreement of $65.07\%$ at iteration~5 and rejects all four edits at iterations 6--9. All five style dimensions must pass together, so a layout fix earns no credit if it breaks the narrative. StePO counts these regressions and narrows the next edit to protect rules that already work.

\textbf{Ablations.} Replacing ASC with a fixed $15\%$ edit budget reduces style agreement to $48.8\%$. Without SPR, the render rate peaks at $81.6\%$, but style agreement falls to $47.7\%$, just above the factory prompt. The fixed budget keeps edits broad even when only one rule needs repair. Without SPR, local additions preserve the output format but leave the planner's decision order unchanged, even when it chooses a style before settling the layout.

The regular loop alone achieves the highest fidelity at $89.0\%$ but only $59.2\%$ style agreement. Adding MR-SAR raises style agreement to $70.8\%$ at a cost of $4.5$ points in fidelity. Compression recovers $2.3$ points of fidelity and adds $1.6$ points of style agreement. During causal analysis at iterations 14--19 in Figure~\ref{fig:teaser}(c), MR-SAR first tests groups of edits, then removes individual factors to isolate their effects. It rules out harmful edits and identifies factors that help alone or work better together. The selected combination trades a small loss in fidelity for a larger gain in style agreement.

\textbf{Compression.} MR-SAR selects the combination first evaluated at iteration~3. StePO tests four compressed drafts at iterations 20--23 in Figure~\ref{fig:teaser}(c). The retained draft at iteration~20 cuts prompt length by $37.15\%$, from $61{,}757$ to $38{,}814$ characters, and raises training agreement from $77.65\%$ to $82.97\%$. Length alone does not explain the gain: the draft at iteration~22 has the same length but scores $4.26$ points lower. The compressor merges duplicate rules while keeping the selected factors intact. Regular edits resume at iteration~24. Training agreement peaks at $90.56\%$ with the $40{,}998$-character prompt at iteration~25. StePO retains it for testing and rejects the edits at iterations 26--27. Appendix~\ref{app:ledger} lists all 27 evaluations.

\subsection{Results on ViStoryBench}
\label{sec:vistory}

StePO raises mean prompt alignment from $1.475$ to $2.792$ in Table~\ref{tab:vistory}, an $89\%$ gain over the factory prompt. ProTeGi scores $2.028$ and GEPA $2.366$. GEPA leads on shot composition, while StePO leads on the other three dimensions. With all four dimensions weighted equally, character interaction and individual action contribute $0.300$ points, about $70\%$ of StePO's $0.426$-point lead over GEPA.

StePO renders the requested number of characters in $73.56\%$ of shots, compared with $57.96\%$ for GEPA and $54.43\%$ for ProTeGi. Character count matters for interaction scores because the shot must include everyone involved. Shot 13 in Figure~\ref{fig:teaser}(e), for example, calls for two characters standing before a vault. Correct framing alone cannot compensate for a missing character.

All three optimizers improve character resemblance to the references (CIDS-Cross). StePO gains the most, from $0.460$ to $0.588$. Only StePO also improves identity consistency across shots (CIDS-Self), raising the factory score of $0.709$ to $0.726$. ProTeGi and GEPA score below the factory prompt at $0.641$ and $0.649$, respectively.

For visual style, StePO matches the reference images most closely (CSD-Cross), but the factory prompt gives the most consistent style across shots (CSD-Self). StePO also leads on aesthetics (Aes). ProTeGi has the highest Inception score (Inc) and the lowest rate of copying from references (CFL).

\subsection{Results on BBH}
\label{sec:bbh}

StePO achieves $94.47\%$ macro accuracy on BBH, up $4.09$ percentage points over the factory instruction. GEPA and ProTeGi follow at $93.58\%$ and $93.40\%$ in Table~\ref{tab:bbh-macro}. OPRO and TextGrad each gain just over two points.

\begin{table}[t]
\caption{BBH accuracy in percent across 27 tasks, averaged over three runs. Gain is measured in percentage points over the factory instruction. Best in \textbf{bold}, second best \underline{underlined}.}
\label{tab:bbh-macro}
\centering
\small
\setlength{\tabcolsep}{1.0pt}
\renewcommand{\arraystretch}{1.15}
\begin{tabular*}{\columnwidth}{@{\extracolsep{\fill}}lcccccc>{\columncolor{ours}}c@{}}
\toprule
& Factory & OPRO & TextGrad & aPSF & GEPA & ProTeGi & StePO \\
\midrule
Acc. & 90.38 & 92.63 & 92.50 & 83.43 & \underline{93.58} & 93.40 & \textbf{94.47} \\
Gain & -- & +2.25 & +2.12 & $-6.95$ & \underline{+3.20} & +3.02 & \textbf{+4.09} \\
\bottomrule
\end{tabular*}
\end{table}

The factory instruction already scores at least $95\%$ on 17 tasks. On the other ten, StePO raises mean accuracy from $76.17\%$ to $86.66\%$. These ten tasks contribute $3.88$ of the $4.09$ points of overall improvement. Appendix~\ref{app:bbh} reports the scores and search budgets for each task.

The Dyck Languages task alone accounts for $0.58$ of StePO's $0.89$-point lead over GEPA. StePO reaches $71.17\%$ on this task, compared with $55.50\%$ for GEPA and $59.50\%$ for both TextGrad and ProTeGi. GEPA leads on disambiguation and geometric shapes, ProTeGi on sports understanding, and OPRO on causal judgement. On Ruin Names, StePO trails the factory instruction by four points.
Our aPSF implementation scores $83.43\%$. It disables reflection and rewrites the entire instruction when it cannot locate the target span.
\FloatBarrier

\section{Conclusion}
\label{sec:conclusion}

StePO is a general framework for task-level prompt optimization. It uses the same search procedure for short reasoning instructions and long system prompts for multi-image generation. In both settings, two edits can yield the same net gain yet introduce very different numbers of errors. StePO uses repeated evaluations to distinguish recurring failures from noise. It tracks fixes and regressions separately for each metric and uses them to set the next edit budget.

Long prompts pose a further challenge: the right rules can appear in the wrong order or apply too broadly. StePO reorders steps and narrows the scope of conflicting rules. When a gain on one metric requires sacrificing another and the search stalls, MR-SAR tests combinations of edits from the leading prompts to discard harmful changes and identify rules that work better together. To curb prompt growth, StePO merges duplicate instructions while keeping the selected rules intact.

On LeadGrid, both edit size and prompt structure matter. Fixing the edit budget and restricting edits to local additions each cost more than 23 percentage points of hit-style agreement in separate ablations. On ViStoryBench Lite, StePO improves prompt alignment and preserves character identity more consistently across shots. The gains extend to tasks with a single objective: starting from a one-sentence instruction, StePO raises macro accuracy across 27 BBH tasks by $4.09$ percentage points.

\textbf{Limitations and future work.} Repeated evaluations are costly. Attribution is limited to the prompt variants tested. Our audit catches copied identifiers but can miss case-specific rules phrased as general instructions. We plan to study how to detect such rules and when additional evaluations justify their cost.

\FloatBarrier

\section*{AI Disclosure Statement}

Large language models were used in three ways in this work: as the planner, examiner, optimizer, judger and other modules of the StePO framework under study; to assist research ideation, experimental design, implementation and the running of experiments; and as assistants for drafting and language-editing this manuscript. The authors verified the experimental protocol, numerical results and conclusions against the experimental logs, metric definitions and source code, and revised any AI-assisted passage that disagreed with those records. The authors take full responsibility for the paper, and no LLM is an author.
\section*{Impact Statement}

This paper presents work whose goal is to advance the field of Machine Learning by making long system prompts for multi-image generation pipelines optimizable under noisy, multi-objective feedback. The method is general and applies to any other task-level prompt optimization problem. Potential societal consequences include more efficient and more controllable generative advertising and storytelling systems, as well as a reduced inference-time token cost. Because the method optimizes a planner prompt against automated judges, deployed systems should retain human oversight for factual accuracy, brand safety and content compliance; our compliance metric and guardrail are application-specific and do not substitute for such oversight. We do not release the proprietary planner prompts or internal requests, and will release only the optimization loop and a configuration for the public benchmark.

\bibliography{references}
\bibliographystyle{icml2027}

\newpage
\appendix
\onecolumn

\section{Implementation Details}
\label{app:impl}

\textbf{Agent implementation.} We built StePO as a single prompt optimization agent with distinct roles. Each role calls a language or vision-language model directly through its API. We use lighter models to review cases in parallel and a long-context model to rewrite the prompt. Our own code coordinates the roles and handles all remaining operations, including tracking fixes and regressions, computing edit distances and span differences, updating the step budget, and checking output constraints. StePO does not invoke any prebuilt agent.

\textbf{Key hyper-parameters.}
\begin{table}[!ht]
\centering
\small
\begin{tabular}{lll}
\toprule
Symbol & Meaning & Value \\
\midrule
$R$ & full evaluations per candidate (training / LeadGrid test) & $3$ / $6$ \\
$\lceil 2R/3\rceil$ & failures needed to enter the high-frequency failure table & $2$ of $3$ \\
\midrule
$B_0,\ B_{\min},\ B_{\max}$ & initial, minimum and maximum step budget & $0.60,\ 0.03,\ 0.85$ \\
$\tilde B_{\max}$ & expansion cap once the parent is not the factory prompt & $0.45$ \\
$\lambda_{\mathrm{cdr}},\ \lambda_g,\ c$ & collateral-damage weight, guardrail weight, and the highest ratio counted in Eq.~\ref{eq:netgain} & $2.0,\ 0.5,\ 2$ \\
$\delta$ & deadband on $G_t$ & $1.0$pp \\
$\gamma_{+},\ u$ & expansion factor and used-budget fraction & $1.25,\ 0.8$ \\
$\beta,\ \alpha$ & rescaling after a small successful edit & $0.75,\ 1.5$ \\
$\gamma_{-}$ & shrink factor after harm & $0.5$ \\
$\theta_{\text{cdr}},\ \delta_g,\ \delta_w$ & harm triggers: CDR, guardrail drop, single-metric drop & $1.35,\ 3.0$pp$,\ 1.5$pp \\
$h(B_t,d_t)$ & flat round: $0.7B_t$ if $d_t\ge vB_t$, else $\min(1.3B_t,B_{\max})$ & $v=0.6$ \\
$K_{\text{esc}},\ B_{\text{esc}},\ B_{\text{probe}}$ & escape reset: reverts, budget threshold, probe budget & $4,\ 0.08,\ B_0$ or $0.25$ \\
\midrule
$\varepsilon$ & Pareto tolerance & $0.5$pp \\
$K_{\text{rev}},\ B_{\text{stall}}$ & MR-SAR trigger: consecutive reverts, budget threshold & $5,\ 0.08$ \\
$V_{\max}$ & maximum number of ablation variants & $8$ \\
$\eta$ & noise floor for interactions and the MR-SAR winner & $2.0$pp \\
\midrule
$\rho_0$ & characters removed by the first compression & $0.5$ \\
$\eta_c$ & maximum primary drop for accepting a compression & $2.0$pp \\
$[B^{\text{post}}_{\min},B^{\text{post}}_{\max}]$ & step budget after compression & $[0.08,\ 0.15]$ \\
\bottomrule
\end{tabular}
\end{table}

\subsection{Repeated Evaluation and Collateral Damage}
\label{app:consensus}

\textbf{Request-level votes.} For a binary metric $m$, let $s_m(P,i,r)$ indicate whether request $i$ passes under prompt $P$ in run $r$. We define the pass vote as
\[
\mathrm{Maj}_m(P,i)=
\mathbf{1}\!\left[\sum_{r=1}^{R}s_m(P,i,r)\ge \lceil 2R/3\rceil\right].
\]
The failure table uses the same threshold on the number of failures. With $R=3$ training runs, two matching outcomes determine the vote. These votes identify recurring failures and changes on individual requests. The \emph{Judger} receives the mean metric scores over all runs.

\textbf{Fixed and broken requests.} Let $P_t$ be the parent chosen in round $t$ and $P'_t$ the proposed edit. We compare their votes on the same requests, separately for each metric:
\begin{align*}
\mathrm{Fixed}_{t,m}  &= \{i:\mathrm{Maj}_m(P_t,i)=0,\ \mathrm{Maj}_m(P'_t,i)=1\},\\
\mathrm{Broken}_{t,m} &= \{i:\mathrm{Maj}_m(P_t,i)=1,\ \mathrm{Maj}_m(P'_t,i)=0\}.
\end{align*}
These sets determine the CDR in Eq.~\eqref{eq:cdr}. If an edit fixes no requests, its CDR equals the number it breaks. The vote comparison and counts are computed by \texttt{case\_collateral\_stats} in \texttt{trust\_region.py}.

\textbf{What the Optimizer sees.} On LeadGrid, \texttt{packet.py} lists every recurring failure by case ID. For reference fidelity, it limits the explanation to 160 characters per case. For each of the five style dimensions, it includes all failing IDs but shows the target and observed attributes for only the first six cases.

If recent edits to the same parent were reverted, the next packet also lists fixed and broken cases by metric and subdimension. This \emph{Broken-Case Guard} helps the \emph{Optimizer} narrow a rule that fixed one group of requests at the expense of another.

\subsection{Adaptive Step Control: Update Rule}
\label{app:asc}

\textbf{Step size and gain.} A line-level diff counts the characters inserted, deleted, or replaced between $P_t$ and $P'_t$. Dividing this count by $|P_t|$ gives $d_t$. The target $B_t$ lies in $[B_{\min},B_{\max}]$. Let $\bar f_m(P)$ and $\bar g(P)$ denote the $R$-run means of primary metric $m$ and the render rate, respectively. For pass rates, changes are in percentage points. The terms in Eq.~\ref{eq:netgain} are
\[
\overline{\Delta f}_t=\frac{1}{M}\sum_{m=1}^M\bigl[\bar f_m(P'_t)-\bar f_m(P_t)\bigr],
\qquad
\overline{\mathrm{CDR}}_t=\frac{1}{M}\sum_{m=1}^M\mathrm{CDR}_{t,m},
\qquad
D^g_t=\max\{0,\bar g(P_t)-\bar g(P'_t)\}.
\]
The weights $\lambda_{\mathrm{cdr}}$ and $\lambda_g$ scale the penalties for collateral damage and a lower render rate. The cap $c$ limits the influence of a large CDR when an edit fixes few requests.

\textbf{Harm thresholds.} The controller in \texttt{scope\_controller.py} uses the harm branch of Eq.~\eqref{eq:asc} if $G_t\le-\delta$, any primary metric exceeds the CDR threshold $\theta_{\mathrm{cdr}}$, the render rate drops by at least $\delta_g$, or a reverted edit lowers any primary metric by at least $\delta_w$. The last three tests use individual metrics, so an improvement elsewhere cannot mask the regression.

\textbf{Other rounds.} The fallback rule uses a step-size threshold $v$ distinct from the success threshold $u$. It sets $h(B_t,d_t)=0.7B_t$ if $d_t\ge vB_t$ and $\min(1.3B_t,B_{\max})$ otherwise.

\textbf{Expansion and reset.} Once the parent differs from the factory prompt, expansions are capped at $\tilde B_{\max}<B_{\max}$. After $K_{\text{esc}}$ consecutive reverts, if $B_{t+1}\le B_{\text{esc}}$, ASC resets the budget to $B_{\text{probe}}$ for an exploratory edit.

\textbf{Why we dropped predicted gains.} An early controller divided the observed gain by the gain the \emph{Optimizer} predicted before evaluation. Across eight consecutive reverted rounds on LeadGrid (and seven late rounds of an earlier 16-round prototype), the \emph{Optimizer} predicted a positive gain in every round while the realized change was negative (Appendix~\ref{app:step_evidence}).
ASC uses measured outcomes instead. The \emph{Optimizer} also sees the gain per percentage point of edited text, $G_t/\max(100d_t,1)$. This diagnostic does not determine which branch of Eq.~\ref{eq:asc} applies.

\subsection{Role Inputs and Data Hygiene}

\textbf{Static system-prompt slots vs.\ dynamic runtime packet assembly.} Each role separates its static role contract (\texttt{prompts/*.md} containing \texttt{\{\{slot\}\}} placeholders filled once from task configuration) from its dynamic per-round \texttt{user} payload assembled by deterministic code: (1) \emph{Chooser} and \emph{Categorizer} receive only candidate-pool metric matrices or sanitized per-case failure summaries (\texttt{root\_cause}, \texttt{action\_type}, \texttt{target\_section}, \texttt{fix\_direction}) with zero raw case inputs; (2) \emph{Examiner} processes each failed case's multimodal evidence bundle (rendered grids/shots, reference images, and planner JSON slices) in parallel; (3) \emph{Optimizer} receives the self-contained \texttt{packet.md} (inlining the full parent prompt, ASC budget and SPR operator directives, the $\ge 2/3$ consensus failure table, the Broken-Case Guard table, representative cluster reviews, and the historical lesson ledger \texttt{lessons.md}); and (4) \emph{Judger} and \emph{Verifier} receive the $R=3$ evaluation matrix, case-level fix/break tallies, and full parent-to-child diffs to issue \texttt{KEEP/REVERT} rulings and rewrite verified causal lessons into \texttt{state/lessons.md}.

\textbf{Data hygiene.} Optimizers never receive raw per-case artifact JSON. They receive the Examiner's diagnoses for every failure on the analysis run, together with the high-frequency failure table that keeps only requests failing in at least $\lceil 2R/3\rceil$ runs. The offline audit rejects drafts that copy case-level input details---such as a specific request's identifier---into the prompt being optimized, and verifies all frozen placeholders and output keys.

\newcommand{\appendixTableStyle}{%
  \centering\small
  \setlength{\tabcolsep}{3pt}%
  \renewcommand{\arraystretch}{1.15}%
}
\newcommand{\bbhColumn}[1]{\makebox[0.078\linewidth]{#1}}
\newcommand{\bbhTableHeader}{%
  \toprule
  \makebox[0.34\linewidth][l]{Task} & \bbhColumn{Factory} & \bbhColumn{OPRO} & \bbhColumn{TextGrad} &
  \bbhColumn{aPSF} & \bbhColumn{GEPA} & \bbhColumn{ProTeGi} & \bbhColumn{StePO} \\
  \midrule
}

\section{Positioning Against Prior Work}
\label{app:related}

Table~\ref{tab:related} compares StePO with the methods in Section~\ref{sec:related}. Task-level methods optimize one prompt for all requests. A ``fixed'' prompt is hand-written and never optimized. Structure refers to reorganizing the prompt.

\begin{table*}[!ht]
\caption{Comparison with prior work. Noise control filters one-off failures across runs. Step control adjusts edit size from measured outcomes. Attribution uses ablations to identify useful spans. Only StePO locks these spans before compression.}
\label{tab:related}
\appendixTableStyle
\setlength{\tabcolsep}{6.61pt}
\newcommand{\absent}{\textcolor{black!35}{\ding{55}}}
\newcommand{\present}{\ding{51}}
\begin{tabular}{lccccccc}
\toprule
Method & \shortstack{Task\\level} & \shortstack{Multi-\\image} & \shortstack{Noise\\control} & \shortstack{Step\\control} & Structure & Attribution & Compression \\
\midrule
OPT2I~\citep{opt2i} & \absent & \absent & \absent & \absent & \absent & \absent & \absent \\
Maestro~\citep{maestro} & \absent & \absent & \absent & \absent & \absent & \absent & \absent \\
GenPilot~\citep{genpilot} & \absent & \absent & \absent & \absent & \absent & \absent & \absent \\
PRISM-DUEL~\citep{prismduel} & \absent & \absent & \present & \absent & \absent & \absent & \absent \\
Auto-T2IS~\citep{autot2is} & fixed & \present & \absent & \absent & \absent & \absent & \absent \\
VISTA~\citep{vista} & fixed & \present & \absent & \absent & \absent & \absent & \absent \\
ProTeGi~\citep{protegi} & \present & \absent & \absent & \absent & \absent & \absent & \absent \\
TextGrad~\citep{textgrad} & \present & \absent & \absent & \absent & \absent & \absent & \absent \\
DSPy~\citep{dspy} & \present & \absent & \absent & \absent & \absent & \absent & \absent \\
MIPROv2~\citep{miprov2} & \present & \absent & \absent & \absent & \absent & \absent & \absent \\
GEPA~\citep{gepa} & \present & \absent & \absent & \absent & \absent & \absent & \absent \\
ACE~\citep{ace} & \present & \absent & \absent & \absent & \absent & \absent & \absent \\
GRACE~\citep{grace} & \present & \absent & \absent & \absent & \absent & \absent & \present \\
aPSF~\citep{apsf} & \present & \absent & \absent & \absent & \absent & \present & \present \\
ProCut~\citep{procut} & \present & \absent & \absent & \absent & \absent & \present & \present \\
Coding agents\textsuperscript{*} & \present & \absent & \absent & \absent & \absent & \absent & \absent \\
\midrule
\rowcolor{ours}
\textbf{StePO (ours)} & \present & \present & \present & \present & \present & \present & \present \\
\bottomrule
\multicolumn{8}{@{}l}{\small\textsuperscript{*}Coding agents: \citet{casd,ruleevolve,xue2026past,zhang2026revisiting}.}
\end{tabular}
\end{table*}

\section{LeadGrid Training Trajectory}
\label{app:ledger}

Figure~\ref{fig:teaser} and Table~\ref{tab:leadgrid-trajectory} start with the factory prompt at iteration~1 and include rejected edits. After testing six variants at iterations 14--19, MR-SAR selects the combination from iteration~3 and reuses its scores. Table~\ref{tab:baseline-trajectory} reports the corresponding prompt lengths and hit-style agreement across iterations for TextGrad, GEPA, and the self-iterating coding agent.

\begin{table}[!ht]
\caption{StePO training results in Figure~\ref{fig:teaser}. Each score averages three runs on the 50 LeadGrid training requests. Iterations 14--15 test the two main factors separately, 16--18 remove individual rules, and 19 tests a narrower rule scope.}
\label{tab:leadgrid-trajectory}
\appendixTableStyle
\begin{tabular*}{\linewidth}{@{\extracolsep{\fill}}clrrl@{}}
\toprule
Iteration & StePO stage & Characters & Agreement & Edit or decision \\
\midrule
1 & Factory prompt & 39,977 & $22.40\%$ & Baseline \\
2 & Regular edit & 53,098 & $48.77\%$ & Keep \\
3 & Regular edit & 61,757 & $77.65\%$ & Keep; later selected by MR-SAR \\
4--13 & Regular edits & 59,555--70,951 & $67.63$--$70.81\%$ & Revert all ten \\
14 & Causal ablation & 57,499 & $62.97\%$ & Drop the second factor \\
15 & Causal ablation & 57,356 & $64.11\%$ & Drop the first factor \\
16 & Causal ablation & 59,585 & $67.30\%$ & Remove routing rules \\
17 & Causal ablation & 60,400 & $68.97\%$ & Remove entity relaxation \\
18 & Causal ablation & 59,968 & $67.56\%$ & Remove image lock and whitelist \\
19 & Causal analysis & 62,031 & $74.57\%$ & Test a scope restriction \\
\midrule
20 & Compression & 38,814 & $82.97\%$ & Keep \\
21 & Compression & 35,688 & $79.26\%$ & Not selected \\
22 & Compression & 38,814 & $78.71\%$ & Not selected \\
23 & Compression & 39,891 & $81.23\%$ & Not selected \\
\midrule
24 & Regular edit & 41,508 & $79.33\%$ & Revert \\
25 & Regular edit & 40,998 & $90.56\%$ & Keep for testing \\
26 & Regular edit & 43,822 & $81.12\%$ & Revert \\
27 & Regular edit & 42,958 & $82.82\%$ & Revert \\
\bottomrule
\end{tabular*}
\end{table}

Selection also considers fidelity and render rate. TextGrad keeps iteration~20 at $59.87\%$ and rejects iteration~23 at $69.36\%$. GEPA retains its peak of $66.10\%$ at iteration~21, the coding agent its peak of $65.07\%$ at iteration~5.

\begin{table}[!ht]
\caption{Prompt length (characters) and hit-style agreement across LeadGrid training iterations for the three baselines in Figure~\ref{fig:teaser} (cf.\ Table~\ref{tab:leadgrid-trajectory} for StePO). All methods start from the $39{,}977$-character factory prompt ($22.40\%$ agreement) at iteration~1.}
\label{tab:baseline-trajectory}
\appendixTableStyle
\setlength{\tabcolsep}{2.5pt}
\begin{tabular*}{\linewidth}{@{\extracolsep{\fill}}lcrrl@{}}
\toprule
Method & Iteration & Characters & Agreement & Decision \\
\midrule
TextGrad & 2 & 50,592 & $41.52\%$ & Keep \\
& 3 & 65,712 & $50.47\%$ & Keep \\
& 4--10 & 70,778--73,132 & $49.66$--$61.29\%$ & Revert all seven \\
& 11 & 80,089 & $57.31\%$ & Keep \\
& 12--15 & 65,597--82,211 & $55.38$--$63.08\%$ & Revert all four \\
& 16 & 80,432 & $62.29\%$ & Keep \\
& 17--19 & 84,814--87,077 & $57.31$--$67.68\%$ & Revert all three \\
& 20 & 84,251 & $59.87\%$ & Keep for testing \\
& 21--26 & 74,319--89,364 & $46.84$--$69.36\%$ & Revert all six \\
& 27 & 87,119 & $66.16\%$ & Revert ($+118\%$ length) \\
\midrule
GEPA & 2--9 & 42,614--51,629 & $37.50$--$56.08\%$ & Keep 2, 4, 5, 7, 9 \\
& 10--11 & 44,113--49,765 & $47.18$--$48.99\%$ & Revert both \\
& 12 & 48,150 & $57.38\%$ & Keep \\
& 13--20 & 46,814--53,843 & $44.58$--$65.15\%$ & Revert all eight \\
& 21 & 50,245 & $66.10\%$ & Keep for testing \\
& 22--26 & 49,520--53,304 & $50.40$--$61.91\%$ & Revert all five \\
& 27 & 55,339 & $62.58\%$ & Revert ($+38\%$ length) \\
\midrule
Coding agent & 2 & 41,876 & $61.90\%$ & Keep \\
& 3--4 & 43,394--44,789 & $60.05$--$62.40\%$ & Revert both \\
& 5 & 43,982 & $65.07\%$ & Keep for testing \\
& 6--8 & 44,946--46,502 & $54.89$--$61.35\%$ & Revert all three \\
& 9 & 45,138 & $62.57\%$ & Revert ($+13\%$ length) \\
\bottomrule
\end{tabular*}
\end{table}

\section{Optimizer Forecasts and Late-Stage Edit Dynamics}
\label{app:step_evidence}

Section~\ref{sec:intro} notes that an LLM optimizer neither forecasts the realized impact of its own edits reliably nor regulates its edit scope across optimization stages. We document both observations on the LeadGrid training split starting from the shared factory prompt ($39{,}977$ characters). For each round between parent $P_t$ and child $P'_t$, we report: (1)~the line-level character diff $E_t=\mathrm{EditChars}(P_t,P'_t)$ and fraction $d_t=E_t/|P_t|$ used by \texttt{scope\_controller.py}, which sums the full lengths of all modified lines; (2)~the intra-line character edit count $E^{\mathrm{char}}_t$, which counts only the exact characters inserted, deleted, or replaced within modified lines (excluding unchanged characters on the same line); and (3)~the net length change $\Delta|P|_t=|P'_t|-|P_t|$, i.e., the net characters added to the prompt in round $t$.

\textbf{Self-predicted gains remain optimistic across consecutive reverts.}
Before each evaluation, the \emph{Optimizer} records its expected change on each primary metric. Across eight consecutive reverted evaluations on LeadGrid (iterations 4--11 in Table~\ref{tab:leadgrid-trajectory}), the \emph{Optimizer} predicted a positive gain on both primary metrics every time, with a mean predicted primary gain of $+6.25$pp (ranging from $+5.50$pp to $+7.00$pp: $+3.5$ to $+5.0$pp on reference fidelity and $+7.5$ to $+9.0$pp on hit-style agreement). In contrast, the 3-run measured primary mean changed by $-5.54$pp on average (worst evaluation $-7.54$pp mean, $-10.02$pp on hit-style). An earlier 16-round prototype without step control exhibited the same behavior after reaching its plateau (rounds 10--16): the \emph{Optimizer} predicted $+2.0$pp in all seven rounds while the realized change averaged $-2.54$pp (reaching $-7.30$pp in the worst round). Thus, an optimizer's pre-evaluation forecast provides no signal for when to shrink or halt edits.

\textbf{Existing optimizers lack stage-wise edit control and suffer large late-stage drops.}
Tables~\ref{tab:baseline-trajectory} and~\ref{tab:step_evidence} compare early and late evaluations under the same 26-round budget (iterations 2--27):
\begin{itemize}\setlength{\itemsep}{2pt}\setlength{\parsep}{0pt}
\item \textbf{TextGrad} applies unconstrained gradient-style rewrites throughout all 26 steps (iterations 2--27). Its average line-level edit volume is $29{,}328$ characters ($49.4\%$ of the parent; $11{,}506$ intra-line characters) in the first 10 steps (iterations 2--11), and remains at $31{,}717$ characters ($38.8\%$; $10{,}954$ intra-line characters) in the last 16 steps (iterations 12--27), peaking at $75{,}432$ line-diff characters ($94.2\%$) at iteration~15 and $69{,}290$ characters ($82.2\%$) at iteration~26. Fourteen of its last 16 steps are reverted, with five late steps losing more than $10$pp on a primary metric (up to $-13.24$pp on fidelity at iteration~18 and $-13.03$pp on hit-style at iteration~26). Over the 26 steps, its prompt swells from $39{,}977$ to $87{,}119$ characters ($+118\%$, peaking at $89{,}364$ characters in Table~\ref{tab:baseline-trajectory}).
\item \textbf{GEPA} mutates prompts from 3-case reflective minibatches without a stage-wise step schedule. In its first two rounds (iterations 2--3) it edits only $8{,}554$ and $5{,}481$ line-diff characters ($21.4\%$ and $12.9\%$), which is too local to restructure the factory prompt; in its last 16 rounds (iterations 12--27) it still re-expands to $7{,}936$ line-diff characters ($17.0\%$) at iteration~18 and $9{,}381$ characters ($18.9\%$) at iteration~22. Fourteen of its last 16 candidates fail to surpass the running champion, trailing it by $-6.08$pp on the primary mean and up to $-15.70$pp on hit-style (with four late rounds dropping by $10$pp or more), while the prompt grows to $55{,}339$ characters ($+38\%$ in Table~\ref{tab:baseline-trajectory}).
\item \textbf{Coding agent} (8 rounds, iterations 2--9 in Table~\ref{tab:baseline-trajectory}) rewrites $38{,}907$ line-diff characters ($97.3\%$) at iteration~2 (\texttt{KEEP}) and averages $17{,}738$ characters ($43.4\%$) across iterations 2--5, then rejects all four late edits at iterations 6--9 (averaging $5{,}282$ line-diff characters / $12.0\%$, with hit-style dropping by $-10.18$pp at iteration~6).
\end{itemize}

\textbf{Budget-aligned stage breakdown in StePO.}
Under the same 26-round budget (iterations 2--27 in Table~\ref{tab:leadgrid-trajectory}), Table~\ref{tab:step_evidence} breaks StePO down into five stages ($2+10+6+4+4=26$ rounds):
\begin{enumerate}\setlength{\itemsep}{2pt}\setlength{\parsep}{0pt}
\item \emph{Early restructuring (2 rounds, iterations 2--3):} With $B_0=0.60\to 0.75$, ASC permits two large structural rewrites of $37{,}379$ ($93.5\%$) and $42{,}779$ ($80.6\%$) line-diff characters. Both are accepted (\texttt{KEEP}), raising the primary mean by $+23.29$pp and $+13.11$pp (mean $+18.20$pp).
\item \emph{Pre-attribution annealing (10 rounds, iterations 4--13):} Across the 10 reverted regular edits before causal attribution, ASC halves $B_t$ along $0.45\to 0.031$, reducing average line-level edits to $16{,}542$ characters ($27.5\%$; $8{,}048$ intra-line characters / $13.6\%$) and shrinking the annealed tail at iterations 8--11 down to $8{,}421$ line-diff characters ($13.6\%$; $3{,}795$ intra-line characters / $6.1\%$).
\item \emph{Causal attribution (6 rounds, iterations 14--19):} MR-SAR tests six controlled factor-ablation variants between the two Pareto champions ($25{,}310$ mean line-diff characters / $47.6\%$), confirming that both structural factors are necessary ($+4.67$pp mean primary gain over the single-factor base) and selecting the iteration~3 prompt without an extra evaluation.
\item \emph{Prompt compression (4 rounds, iterations 20--23):} The Compressor evaluates four compact rewrites of the $61{,}757$-character champion (removing $23{,}455$ net characters on average). The retained draft at iteration~20 cuts length by $37.15\%$ to $38{,}814$ characters while raising hit-style agreement by $+5.32$pp ($\overline{\Delta f}=+2.90$pp).
\item \emph{Post-compression refinement (4 rounds, iterations 24--27):} Under a tight post-compression budget ($B_t\in[0.03,0.08]$), edits average $10{,}232$ line-diff characters ($25.6\%$; $3{,}429$ intra-line characters / $8.6\%$) and $+2{,}416$ net characters, with zero drops of $10$pp or more. Iteration~25 ($B_t=0.04$, $2{,}997$ intra-line chars / $7.7\%$) is accepted (\texttt{KEEP}) with $+7.58$pp on hit-style ($\overline{\Delta f}=+2.73$pp) to produce the final $40{,}998$-character champion.
\end{enumerate}

\begin{table*}[!ht]
\caption{Edit volume and primary-metric changes across optimization stages on LeadGrid training evaluations from the shared factory prompt ($39{,}977$ chars). $E_t$ ($d_t$) is the line-level character diff; $E^{\mathrm{char}}_t$ is the intra-line character edit count (excluding unchanged text on modified lines); $\Delta|P|_t=|P'_t|-|P_t|$ is the net prompt length change; $\overline{\Delta f}$ is the two-metric primary mean change; ``Worst $\Delta f_m$'' is the largest single-metric drop; and ``Drops $\le -10$pp'' counts evaluations where at least one primary metric (fidelity or hit-style) drops by $10$ percentage points or more relative to the best prompt found so far.}
\label{tab:step_evidence}
\appendixTableStyle
\setlength{\tabcolsep}{1.6pt}
\begin{tabular*}{\linewidth}{@{\extracolsep{\fill}}lcccccccc@{}}
\toprule
Method / Stage & \shortstack{Evals\\(Iters)} & \shortstack{Mean line diff\\$E_t$ ($d_t$)} & \shortstack{Max line diff\\$E_t$ ($d_t$)} & \shortstack{Intra-line\\$E^{\mathrm{char}}_t$ ($\%$)} & \shortstack{Mean net\\$\Delta|P|_t$} & \shortstack{Mean\\$\overline{\Delta f}$} & \shortstack{Worst\\$\Delta f_m$} & \shortstack{Drops\\$\le -10$pp} \\
\midrule
TextGrad --- Early & 10 (2--11) & $29{,}328$ ($49\%$) & $47{,}658$ ($73\%$) & $11{,}506$ ($20\%$) & $+8{,}324$ & $-2.25$pp & $-7.64$pp & $0$ \\
TextGrad --- Late & 16 (12--27) & $31{,}717$ ($39\%$) & $75{,}432$ ($94\%$) & $10{,}954$ ($13\%$) & $+1{,}670$ & $-2.63$pp & $-13.24$pp & $5$ \\
\midrule
GEPA --- Early & 10 (2--11) & $5{,}749$ ($13\%$) & $8{,}554$ ($21\%$) & $3{,}241$ ($7\%$) & $+2{,}224$ & $-0.79$pp & $-6.62$pp & $0$ \\
GEPA --- Late & 16 (12--27) & $4{,}865$ ($10\%$) & $9{,}381$ ($19\%$) & $2{,}465$ ($5\%$) & $+1{,}744$ & $-6.08$pp & $-15.70$pp & $4$ \\
\midrule
Coding agent --- Early & 4 (2--5) & $17{,}738$ ($43\%$) & $38{,}907$ ($97\%$) & $10{,}736$ ($26\%$) & $+2{,}109$ & $-2.81$pp & $-6.49$pp & $0$ \\
Coding agent --- Late & 4 (6--9) & $5{,}282$ ($12\%$) & $6{,}888$ ($16\%$) & $2{,}074$ ($5\%$) & $+1{,}606$ & $-3.81$pp & $-10.18$pp & $1$ \\
\midrule
\rowcolor{ours}
\textbf{StePO} --- Early restructure & 2 (2--3) & $40{,}079$ ($87\%$) & $42{,}779$ ($94\%$) & $26{,}332$ ($58\%$) & $+10{,}890$ & $+18.20$pp & $-2.67$pp & $0$ \\
\rowcolor{ours}
\textbf{StePO} --- Pre-attribution & 10 (4--13) & $16{,}542$ ($28\%$) & $36{,}966$ ($60\%$) & $8{,}048$ ($14\%$) & $+4{,}202$ & $-4.23$pp & $-10.02$pp & $1$ \\
\rowcolor{ours}
\quad $\hookrightarrow$ Annealed tail & 4 (8--11) & $8{,}421$ ($14\%$) & $10{,}022$ ($16\%$) & $3{,}795$ ($6\%$) & $+2{,}413$ & $-4.97$pp & $-9.31$pp & $\mathbf{0}$ \\
\rowcolor{ours}
\textbf{StePO} --- Causal attribution & 6 (14--19) & $25{,}310$ ($48\%$) & $38{,}852$ ($73\%$) & $15{,}134$ ($29\%$) & $+4{,}932$ & $+4.67$pp & $-8.10$pp & $\mathbf{0}$ \\
\rowcolor{ours}
\textbf{StePO} --- Compression & 4 (20--23) & $93{,}741$ ($152\%$) & $94{,}964$ ($154\%$) & $62{,}266$ ($101\%$) & $-23{,}455$ & $+2.90$pp & $-8.42$pp & $\mathbf{0}$ \\
\rowcolor{ours}
\textbf{StePO} --- Post-compress & 4 (24--27) & $10{,}232$ ($26\%$) & $11{,}922$ ($31\%$) & $3{,}429$ ($9\%$) & $+2{,}416$ & $-4.03$pp & $-9.44$pp & $\mathbf{0}$ \\
\bottomrule
\end{tabular*}
\par\vspace{2pt}
{\footnotesize Note: Each method (except the 8-round coding agent) uses 26 candidate evaluations (iterations 2--27 after the iteration~1 factory baseline). In StePO, the five stages sum to $2+10+6+4+4=26$ evaluations; $\overline{\Delta f}$ reports the accepted draft on \texttt{KEEP} stages (iters 2--3: $+23.29$pp and $+13.11$pp; iter~20: $+2.90$pp) and the reverted-draft mean on edit stages (iter~25 in post-compression is \texttt{KEEP} with $+7.58$pp on hit-style and $\overline{\Delta f}=+2.73$pp).}
\end{table*}

\section{Compression Audit: Coverage and Known Gap}
\label{app:audit}

The offline auditor checks: (1) all frozen placeholders and invariant section titles are present; (2) all required JSON output keys and enumeration formats are preserved; (3) dynamically extracted mechanism anchors from the lesson ledger are present; (4) every clause in the terminal self-check table is annotated with exactly one bound self-check item; (5) surface-level anti-leakage: case-level input details such as a request identifier must not be copied into the prompt. A sixth protocol rule discourages one-to-one lookup branches and per-case scripts; this rule is enforced by the rewrite instruction and the role-isolated information bottleneck, but has no dedicated programmatic detector. We therefore do not claim a formal overfitting guarantee: case-specific conditions that have been rephrased as general-looking clauses can pass the surface checks. Section~\ref{sec:unseen} measures the practical consequence on the test split, demonstrating the generalization performance of each method, while further enhancements to this layer are currently underway..

\section{Per-task BBH Results}
\label{app:bbh}

Table~\ref{tab:bbh-headroom} lists the ten tasks whose factory accuracy is below 95. Table~\ref{tab:bbh-full} lists every task under the protocol of Sec.~\ref{sec:bbh}.

Each optimizer uses 15 full training evaluations on 25 tasks, excluding the factory run. ProTeGi, aPSF, and the remaining optimizers use 23, 24, and 22 evaluations on Geometric Shapes and 21, 20, and 19 on Sports Understanding, respectively.

\begin{table*}[!ht]
\caption{BBH test tasks on which the factory instruction scores below 95. Same protocol as Table~\ref{tab:bbh-macro}.}
\label{tab:bbh-headroom}
\appendixTableStyle
\begin{tabular*}{\linewidth}{@{\extracolsep{\fill}}lcccccc>{\columncolor{ours}}c}
\bbhTableHeader
disambiguation\_qa & 47.50 & 79.50 & 80.50 & \underline{86.50} & \textbf{90.00} & 73.00 & 84.83 \\
dyck\_languages & 53.50 & 53.50 & \underline{59.50} & 52.50 & 55.50 & \underline{59.50} & \textbf{71.17} \\
causal\_judgement & 65.33 & \textbf{80.67} & 66.67 & 68.67 & 73.33 & 70.00 & \underline{74.67} \\
salient\_translation\_error\_detection & 74.00 & 75.00 & 77.00 & 75.50 & \underline{78.50} & 70.00 & \textbf{78.83} \\
geometric\_shapes & 78.00 & 80.00 & 86.50 & 56.50 & \textbf{94.50} & \underline{93.50} & 93.33 \\
sports\_understanding & 85.00 & 94.00 & 90.00 & 91.50 & \underline{95.50} & \textbf{96.50} & 94.67 \\
movie\_recommendation & 86.00 & 95.83 & 88.00 & \textbf{97.50} & 96.00 & 94.00 & \underline{96.67} \\
ruin\_names & \underline{90.50} & 87.50 & 88.00 & 86.50 & 88.00 & \textbf{91.00} & 86.50 \\
snarks & \underline{90.91} & 76.46 & 88.81 & 81.12 & 82.52 & \textbf{91.61} & \underline{90.91} \\
date\_understanding & 91.00 & 92.33 & 94.50 & 85.50 & 90.50 & \textbf{96.00} & \underline{95.00} \\
\bottomrule
\end{tabular*}
\end{table*}

\begin{table*}[!ht]
\caption{BBH test accuracy on all 27 tasks. Each entry is the mean of three test runs. Best in \textbf{bold}, second best \underline{underlined}.}
\label{tab:bbh-full}
\appendixTableStyle
\begin{tabular*}{\linewidth}{@{\extracolsep{\fill}}lcccccc>{\columncolor{ours}}c}
\bbhTableHeader
boolean\_expressions & \textbf{100.00} & \underline{99.83} & \textbf{100.00} & \textbf{100.00} & \textbf{100.00} & \textbf{100.00} & \textbf{100.00} \\
causal\_judgement & 65.33 & \textbf{80.67} & 66.67 & 68.67 & 73.33 & 70.00 & \underline{74.67} \\
date\_understanding & 91.00 & 92.33 & 94.50 & 85.50 & 90.50 & \textbf{96.00} & \underline{95.00} \\
disambiguation\_qa & 47.50 & 79.50 & 80.50 & \underline{86.50} & \textbf{90.00} & 73.00 & 84.83 \\
dyck\_languages & 53.50 & 53.50 & \underline{59.50} & 52.50 & 55.50 & \underline{59.50} & \textbf{71.17} \\
formal\_fallacies & 96.50 & 97.17 & \textbf{100.00} & 90.50 & 95.50 & \underline{99.50} & 97.83 \\
geometric\_shapes & 78.00 & 80.00 & 86.50 & 56.50 & \textbf{94.50} & \underline{93.50} & 93.33 \\
hyperbaton & \underline{99.50} & \underline{99.50} & 99.00 & 97.50 & \underline{99.50} & \textbf{100.00} & 99.33 \\
logical\_deduction\_five\_objects & 99.50 & 99.17 & 98.50 & 79.50 & \textbf{100.00} & 98.50 & \underline{99.67} \\
logical\_deduction\_seven\_objects & 95.50 & 98.17 & 93.50 & 97.50 & \underline{99.00} & \textbf{100.00} & 94.17 \\
logical\_deduction\_three\_objects & \textbf{100.00} & \textbf{100.00} & \textbf{100.00} & \underline{98.00} & \textbf{100.00} & \textbf{100.00} & \textbf{100.00} \\
movie\_recommendation & 86.00 & 95.83 & 88.00 & \textbf{97.50} & 96.00 & 94.00 & \underline{96.67} \\
multistep\_arithmetic\_two & \textbf{100.00} & 99.33 & 99.50 & 99.50 & \textbf{100.00} & 99.00 & \underline{99.67} \\
navigate & \textbf{100.00} & \underline{99.83} & \textbf{100.00} & 99.50 & \textbf{100.00} & 99.50 & \textbf{100.00} \\
object\_counting & \textbf{100.00} & \underline{99.83} & 99.50 & 82.50 & 99.00 & \textbf{100.00} & \underline{99.83} \\
penguins\_in\_a\_table & \underline{99.15} & \textbf{99.72} & \underline{99.15} & 83.76 & 98.29 & \underline{99.15} & 98.86 \\
reasoning\_about\_colored\_objects & 97.50 & \underline{98.50} & \underline{98.50} & 92.50 & \textbf{99.00} & \textbf{99.00} & 98.17 \\
ruin\_names & \underline{90.50} & 87.50 & 88.00 & 86.50 & 88.00 & \textbf{91.00} & 86.50 \\
salient\_translation\_error\_detection & 74.00 & 75.00 & 77.00 & 75.50 & \underline{78.50} & 70.00 & \textbf{78.83} \\
snarks & \underline{90.91} & 76.46 & 88.81 & 81.12 & 82.52 & \textbf{91.61} & \underline{90.91} \\
sports\_understanding & 85.00 & 94.00 & 90.00 & 91.50 & \underline{95.50} & \textbf{96.50} & 94.67 \\
temporal\_sequences & 99.50 & \underline{99.67} & 99.50 & \textbf{100.00} & \textbf{100.00} & \textbf{100.00} & \textbf{100.00} \\
tracking\_shuffled\_objects\_five\_objects & \textbf{100.00} & \underline{99.67} & \textbf{100.00} & 33.00 & 99.50 & \textbf{100.00} & \underline{99.67} \\
tracking\_shuffled\_objects\_seven\_objects & 99.50 & \textbf{100.00} & \textbf{100.00} & 47.50 & \textbf{100.00} & \textbf{100.00} & \underline{99.67} \\
tracking\_shuffled\_objects\_three\_objects & 96.00 & 97.50 & \underline{99.50} & 98.00 & 97.50 & 97.50 & \textbf{99.67} \\
web\_of\_lies & \textbf{100.00} & \underline{99.83} & \textbf{100.00} & 89.00 & \textbf{100.00} & \textbf{100.00} & \textbf{100.00} \\
word\_sorting & 96.00 & \textbf{98.50} & 91.50 & 82.50 & 95.00 & 94.50 & \underline{97.67} \\
\bottomrule
\end{tabular*}
\end{table*}

\FloatBarrier

\end{document}